\documentclass[sigconf,nonacm]{acmart}
\usepackage{amsmath,booktabs,graphicx,array}

\setcopyright{none}
\newcommand{\method}{\textsc{OCT-Bridge}}
\newcommand{\R}{\mathbb{R}}
\newsavebox{\tblbox}
\newcommand{\tabfile}[3]{\begin{table}[t]\caption{#2}\label{tab:#1}\centering\sbox{\tblbox}{\footnotesize\input{table_#3.tex}}\ifdim\wd\tblbox>\columnwidth\resizebox{\columnwidth}{!}{\usebox{\tblbox}}\else\usebox{\tblbox}\fi\end{table}}
\newcommand{\widefile}[3]{\begin{table*}[t]\caption{#2}\label{tab:#1}\centering\sbox{\tblbox}{\footnotesize\input{table_#3.tex}}\ifdim\wd\tblbox>.94\textwidth\resizebox{.94\textwidth}{!}{\usebox{\tblbox}}\else\usebox{\tblbox}\fi\end{table*}}
\newcommand{\figfile}[4]{\begin{figure}[t]\centering\includegraphics[width=.98\columnwidth]{figures/#1.pdf}\caption{#2}\Description{#3}\label{fig:#4}\end{figure}}
\newcommand{\widefig}[4]{\begin{figure*}[t]\centering\includegraphics[width=.78\textwidth]{figures/#1.pdf}\caption{#2}\Description{#3}\label{fig:#4}\end{figure*}}

\begin{document}

\title[Uncertainty-Aware Feature Transport for Retinal OCT]{Cross-Statistic Conditional Feature Transport and Uncertainty-Marginalized Fusion for Incomplete Retinal OCT}

\author{Zeyu Xu, Minghao Liu, Tang Jie, Yuchen Chen, and Jiawei Zheng}
\authornote{Corresponding author.}
\affiliation{%
  \institution{Wuhan University}
  \city{Wuhan}
  \country{China}
}

\renewcommand{\shortauthors}{Xu et al.}
\begin{abstract}
Retinal optical coherence tomography (OCT) classifiers frequently face incomplete spatial observations. Missing regions should neither be treated as low measured tissue intensity nor equated with acquired clinical evidence once statistically imputed. We introduce \method, a feature-space framework that transports information across paired appearance and texture statistics, analytically propagates conditional completion covariance into class-logit space, and fuses the resulting uncertainty-marginalized probabilities with a visible-only direct expert via a reliability-conditioned gate. We evaluate \method{} on real clinical retinal OCT imagery from the OCTMNIST benchmark (MedMNIST v2), derived from 109,309 clinical OCT scans in Kermany et al., using 30,000 training images, 10,832 validation images split between temperature tuning and gate fitting, and all 1,000 held-out test images. Six single-stripe masks are observed during direct-expert training, whereas three compound visibility geometries are strictly held out for transfer auditing. On novel masks, the direct expert attains 0.318 accuracy and 1.623 negative log-likelihood (NLL), whereas conditional-mean transport achieves 0.411 accuracy and \method{} achieves 0.407 accuracy with 1.491 NLL. Joint cross-statistic covariance consistently lowers hidden-feature reconstruction error relative to mean filling and a block-covariance ablation, yet logit marginalization does not uniformly improve NLL and adaptive gating offers negligible gains over fixed fusion. A retrospective class-prior sensitivity analysis further exposes severe minority-class failure alongside improved probability fit under uniform-prior reweighting. These findings establish feature transport as a tractable mechanism for incomplete OCT while highlighting the practical limits of Gaussian completion, class imbalance, and distribution shift.
\end{abstract}


\maketitle
\raggedbottom
\setlength{\emergencystretch}{1em}

\section{Introduction}
Optical coherence tomography (OCT) captures depth-resolved optical scattering and serves as a cornerstone modality for noninvasive retinal assessment \citep{huang1991}. Automated retinal disease classification and referral from OCT scans have been extensively studied with deep learning \citep{kermany2018,defauw2018}. A fundamental computational challenge arises whenever only a spatial subset of an OCT image is available: how should a classifier exploit the observed region, and how should uncertainty regarding absent regions modulate its predictive distribution?

Recent work on radiographic world models emphasizes structured representations of visual evidence for clinical reasoning \citep{xi2026radiographic}. This underscores a critical epistemic boundary between acquired measurements and model-inferred completions. A missing spatial region contains no newly acquired clinical information; while conditional estimation can infer plausible statistics from visible context, those estimates cannot be treated as observed tissue features. An uncertainty-aware pipeline must therefore make the downstream impact of missing evidence explicit.

Standard classification pipelines assume fixed-shape inputs. When regions are occluded, naive remedies replace absent entries with constants or unconditional means before invoking a complete-image classifier, distorting predictions whenever missing coordinates are informative. Controlled corruption benchmarks \citep{hendrycks2019} and dataset-shift evaluations \citep{ovadia2019} show that predictive confidence under altered inputs rarely tracks true reliability. Known binary missingness masks offer a uniquely interpretable testbed because the observation indicator is exact.

A visible-only predictor avoids imputing hidden values but can overfit its training mask geometries. Conversely, conditional feature transport adapts a complete-image head to arbitrary visible subsets, yet point-estimate imputation obscures the variance of unobserved features. In \method, we bridge both paradigms directly in feature space without pixel-level image reconstruction. We extract tile-indexed intensity and local texture statistics, fit a shrinkage-regularized joint covariance across space and statistic families, and compute conditional hidden-feature moments given any observed subset. Propagating the conditional covariance through a linear classification head yields a tractable distribution in class-logit space, over which class probabilities are marginalized. An independently trained visible-only expert processes observed features and binary visibility indicators, and a separately fitted mixture gate combines both distributions using reliability descriptors.

We audit \method{} on real clinical retinal OCT images from OCTMNIST \citep{yang2023}, a four-class benchmark derived from the clinical OCT archive of Kermany et al.\ \citep{kermany2018}. Preserving the official train, validation, and test partitions, we evaluate transfer from six familiar stripe masks to three strictly held-out compound visibility geometries. Our hypothesis targets controlled cross-statistic feature recovery and mask-geometry transfer rather than pixel-level anatomical reconstruction or clinical diagnostic deployment.

Our main contributions are threefold:
\begin{itemize}
    \item \textbf{Cross-statistic conditional transport and logit propagation:} We formulate a tractable feature-space completion rule that couples intensity and texture statistics via joint shrinkage covariance and analytically propagates missing-feature uncertainty into class-logit space.
    \item \textbf{Auditable expert fusion:} We combine the uncertainty-marginalized teacher with a mask-augmented visible-only expert through a reliability-conditioned probability mixture, isolating the role of adaptive gating against fixed-weight fusion.
    \item \textbf{Empirical audit on real clinical OCT:} Across 1,000 held-out OCTMNIST test images and ten visibility geometries, we evaluate feature recovery, calibration, paired error transitions, selective risk, and class-prior sensitivity under controlled missingness.
\end{itemize}

\section{Related Work}

\subsection{Retinal OCT and Image Representations}
Modern retinal OCT recognition relies heavily on hierarchical deep representations such as residual networks \citep{he2016}. By design, our complete-image teacher uses a transparent linear head over local intensity and gradient-based texture descriptors \citep{dalal2005}. This controlled setup isolates the exact mechanics of missingness operators and covariance propagation rather than benchmarking state-of-the-art diagnostic backbones.

Broader medical representation learning also investigates linking complementary views and modalities, including contrastive image--text alignment \citep{radford2021,zhang2022} and multimodal medical image binding via shared text embeddings \citep{liu2026multimodal}. In contrast, \method{} bridges two deterministic statistic families extracted from the same OCT slice without text supervision or multimodal pretraining, sharing the conceptual goal of leveraging cross-representation correlations while remaining strictly self-contained in single-modality feature space.

\subsection{Missing Measurements and Conditional Models}
Statistical missing-data theory distinguishes observed measurements from imputed values and formalizes how missingness uncertainty affects downstream inference \citep{little2019,rubin1987}. Multiple imputation motivates averaging predictions across plausible completions rather than relying on a single point estimate. Our Monte Carlo logit marginalization draws on this intuition without claiming Rubin's rules for clinical parameter inference.

Direct discriminative learning over incomplete inputs---such as max-margin models for absent features \citep{chechik2008}---avoids explicit imputation by conditioning on feature availability. We compare a pooled mask-augmented direct expert against covariance-based transport on identical features. To stabilize conditional covariance estimation among correlated local tiles, we apply shrinkage toward the identity, echoing ridge regularization principles \citep{hoerl1970}.

\subsection{Predictive Reliability and Expert Fusion}
Mixtures of local experts \citep{jacobs1991} weight complementary predictors conditioned on input characteristics. Here, one expert carries conditional completion uncertainty from a complete-image teacher, while the other is discriminatively trained on masked inputs.

Temperature scaling \citep{guo2017} calibrates class probabilities on validation data, and proper scoring rules \citep{gneiting2007} motivate evaluating NLL and multiclass Brier score \citep{brier1950} alongside accuracy. Because calibration degrades under clinical population and acquisition shift \citep{subbaswamy2020,finlayson2021}, we audit uncertainty empirically rather than treating probabilities as guaranteed clinical risk bounds. Finally, selective classification \citep{geifman2017} motivates our retrospective risk--coverage analysis across confidence thresholds.

\widefig{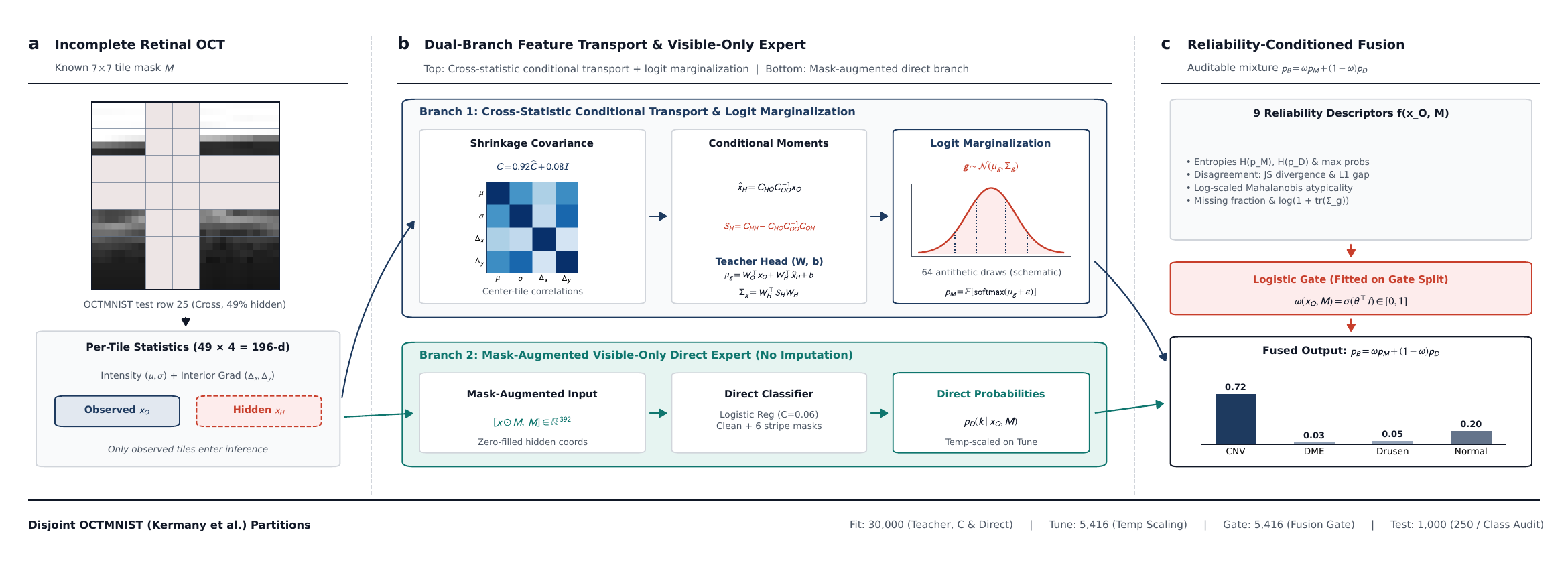}{Overview of \method. A known binary visibility mask partitions tile-level intensity and texture statistics into observed and hidden sets. The conditional transport branch estimates hidden moments via joint shrinkage covariance and propagates uncertainty through a fixed teacher head into logit space. A mask-augmented direct branch processes only observed features. A separately fitted reliability gate fuses both probability distributions while exposing the mixture weight for auditing.}{Flow diagram showing observed OCT tiles, the conditional covariance and logit-marginalization branch, the visible-only direct branch, and the reliability-conditioned fusion gate.}{architecture}

\section{Problem Formulation}

\subsection{Observations and Feature Missingness}
Let $X \in [0,1]^{28 \times 28}$ denote a grayscale retinal OCT crop with diagnostic label $Y \in \{0,1,2,3\}$. A known binary mask $M$ specifies the spatial region accessible to the predictor. Partitioning $X$ into 49 disjoint $4 \times 4$ tiles, we extract four statistics per tile: intensity mean, intensity standard deviation, mean absolute horizontal difference, and mean absolute vertical difference (computed strictly within each tile). This yields a feature vector $x \in \R^{196}$ whose coordinates inherit exact visibility states without leaking hidden pixels.

For any tile-aligned mask, let $O$ and $H$ index the observed and hidden coordinates, respectively. Feature vectors are standardized using training-split means and variances. During inference, only $x_O$ is visible; withheld coordinates $x_H$ are never exposed to the classifier and are retained solely for post-hoc reconstruction auditing. While the image-level label $Y$ remains fixed under masking, removing informative tiles may render individual crops ambiguous; correct classification does not imply lesion localization.

\subsection{Design Objectives}
We aim to transfer a complete-image classification head to arbitrary visible subsets, propagate missing-feature uncertainty into class probabilities, and retain a visible-only pathway when completion is unreliable. We distinguish \emph{familiar} mask geometries (sampled during direct-expert training and gate fitting) from \emph{novel} geometries strictly excluded from all training and validation stages to audit topological transfer within the same clinical archive.

\section{Methodology}

\subsection{Complete-Image Score Function}
We fit a multinomial logistic regression teacher on standardized complete-image features. Its temperature-scaled logit vector is
\begin{equation}
 g(x) = W^\top x + b, \qquad W \in \R^{196 \times 4},
\end{equation}
where $W$ and $b$ absorb division by the positive temperature fitted on the tuning split, yielding teacher probabilities $p_T(y=k \mid x) = \mathrm{softmax}(g(x))_k$. The affine head enables exact first- and second-moment propagation into logit space.

\subsection{Cross-Statistic Conditional Transport}
From standardized complete training features, we compute the empirical covariance $\widehat{C}$ and apply isotropic shrinkage:
\begin{equation}
 C = (1 - \lambda_C)\widehat{C} + \lambda_C I, \qquad \lambda_C = 0.08.
\end{equation}
Approximating the centered feature distribution as zero-mean Gaussian $\mathcal{N}(0, C)$ and partitioning $C$ into blocks $C_{OO}, C_{OH}, C_{HO}, C_{HH}$, positive definiteness guarantees invertibility of $C_{OO}$ for any nonempty $O$. The conditional hidden-feature moments follow directly:
\begin{align}
 \widehat{x}_H &= C_{HO} C_{OO}^{-1} x_O, \nonumber\\
 S_H &= C_{HH} - C_{HO} C_{OO}^{-1} C_{OH}.
 \label{eq:cond}
\end{align}
This operation performs distributional transport across tile statistics rather than pixel-level inpainting.

To isolate cross-statistic coupling, we construct a \emph{block-covariance} ablation by zeroing all off-diagonal covariance entries between distinct statistic types while retaining within-type spatial correlations under the same shrinkage $\lambda_C$. We also include a \emph{mean-fill} baseline that sets standardized hidden coordinates to zero (the training mean).

\subsection{Uncertainty Propagation in Score Space}
Partitioning the teacher weights into row blocks $W_O$ and $W_H$, the conditional score vector $g \mid x_O$ has approximate mean
\begin{equation}
 \mu_g = W_O^\top x_O + W_H^\top \widehat{x}_H + b
\end{equation}
and projected covariance
\begin{equation}
 \Sigma_g = W_H^\top S_H W_H.
 \label{eq:logitcov}
\end{equation}
Unlike an isotropic confidence penalty, $\Sigma_g$ captures how missing feature directions align with the classification head: absent features with high variance but small weight projections induce little logit uncertainty, whereas task-sensitive missing coordinates induce substantial spread.

\begin{proposition}[Conditional Score-Space Moments]
If the complete feature vector follows the conditional Gaussian model $x_H \mid x_O \sim \mathcal{N}(\widehat{x}_H, S_H)$ and the score head $g(x) = W^\top x + b$ is affine, then Equation~\eqref{eq:logitcov} gives the exact conditional covariance of $g$ given $x_O$. In particular, for any class contrast $v \in \R^4$,
\begin{equation}
 \operatorname{Var}(v^\top g \mid x_O) = (W_H v)^\top S_H (W_H v).
\end{equation}
\end{proposition}

\begin{proof}
Because $x_O$ is fixed conditional on the observed view, $g(x) = (W_O^\top x_O + b) + W_H^\top x_H$ is an affine transformation of $x_H$. By the standard covariance transformation identity, $\operatorname{Cov}(g \mid x_O) = W_H^\top \operatorname{Cov}(x_H \mid x_O) W_H = W_H^\top S_H W_H$, and projecting onto any contrast $v \in \R^4$ yields $\operatorname{Var}(v^\top g \mid x_O) = v^\top \Sigma_g v = (W_H v)^\top S_H (W_H v)$.
\end{proof}

This property is exact under the specified Gaussian model, though empirical OCT features may deviate from Gaussianity; we therefore audit its practical impact directly on held-out test scans. To approximate the marginalized predictive distribution
\begin{equation}
 p_M(k \mid x_O, M) = \mathbb{E}_{\epsilon \sim \mathcal{N}(0, \Sigma_g)}\!\left[\mathrm{softmax}(\mu_g + \epsilon)_k\right],
 \label{eq:marginal}
\end{equation}
we eigendecompose $\Sigma_g = U \Lambda U^\top$ and average softmax probabilities over 64 antithetic draws (32 standard normal vectors and their negatives), reusing mask-specific draws across records for deterministic comparison.

\subsection{Visible-Only Direct Expert}
The direct expert operates without feature imputation, taking the concatenation of zero-filled standardized observed features and the binary coordinate-level visibility mask. A multinomial logistic head is trained on mask-augmented data---generating two masked replicas per training image drawn independently from the clean view and six single-stripe masks---and temperature-scaled on known-mask tuning data.

\subsection{Reliability-Conditioned Probability Fusion}
We combine the marginalized teacher $p_M$ and direct expert $p_D$ in probability space:
\begin{equation}
 p_B = \omega(x_O, M)\, p_M + \bigl(1 - \omega(x_O, M)\bigr)\, p_D,
 \label{eq:mix}
\end{equation}
where $\omega(x_O, M) = \sigma(\theta^\top f(x_O, M)) \in [0,1]$ is a regularized logistic gate over nine standardized (clipped to $[-6,6]$) reliability descriptors: both expert entropies, Jensen--Shannon divergence, $L_1$ predictive disagreement, log observed-feature Mahalanobis atypicality $x_O^\top C_{OO}^{-1} x_O / |O|$, missing fraction, $\log \operatorname{tr}(\Sigma_g)$, and both maximum class probabilities. The gate parameters $\theta$ minimize regularized NLL on the dedicated gate-fitting split (known masks only):
\begin{equation}
 \min_\theta -\frac{1}{n_g} \sum_{i=1}^{n_g} \log\!\left[\omega_i p_{M,i}(y_i) + (1 - \omega_i) p_{D,i}(y_i)\right] + \frac{0.02}{2}\|\theta_{\setminus b}\|^2.
\end{equation}
A \emph{Fixed-mix} baseline fits a single scalar weight $\omega$ on the exact same gate split, isolating the value of case-conditioned gating.

\section{Experimental Setup}

\subsection{Real Clinical Retinal OCT Dataset and Partitions}
All experiments are conducted on \textbf{OCTMNIST} from the MedMNIST v2 benchmark \citep{yang2023}, a real-world clinical retinal OCT dataset derived from 109,309 valid clinical OCT scans in Kermany et al.\ \citep{kermany2018}. The benchmark spans four clinical diagnostic categories: choroidal neovascularization (CNV), diabetic macular edema (DME), drusen, and normal retina, distributed as $28 \times 28$ grayscale crops with official partitions of 97,477 training, 10,832 validation, and 1,000 test images.

We draw a fixed stratified subset of 30,000 training images to fit the feature standardizer, joint covariance, complete-image teacher, and mask-augmented direct expert. The official 10,832-image validation split is stratified into 5,416 temperature-tuning images and 5,416 gate-fitting images. All 1,000 official test images remain strictly held out for primary evaluation (Table~\ref{tab:splits}). Notably, the official test split is class-balanced (250 images per class), whereas the training and validation splits exhibit strong class imbalance favoring normal and CNV scans. Because distributed MedMNIST arrays do not expose patient-level identifiers, within-patient correlation across splits cannot be independently audited.

\tabfile{splits}{Exact image counts by experimental role and clinical category in OCTMNIST (Kermany et al.).}{splits}

\subsection{Controlled Missingness Protocol}
We define ten tile-aligned visibility states (Table~\ref{tab:masks} and Figure~\ref{fig:views}): the clean view, six familiar single-stripe masks (three horizontal \emph{axial} row stripes and three vertical \emph{lateral} column stripes, each hiding 14/49 tiles), and three strictly held-out \emph{novel} compound geometries: \textit{Cross} (intersecting middle stripes, 24/49 hidden, 49.0\%), \textit{Wide-mid} (four consecutive interior rows, 28/49 hidden, 57.1\%), and \textit{Checker} (alternating checkerboard tiles, 25/49 hidden, 51.0\%). Because novel geometries differ in both topology and missing area, transfer differences reflect combined structural and severity shift.

\widefig{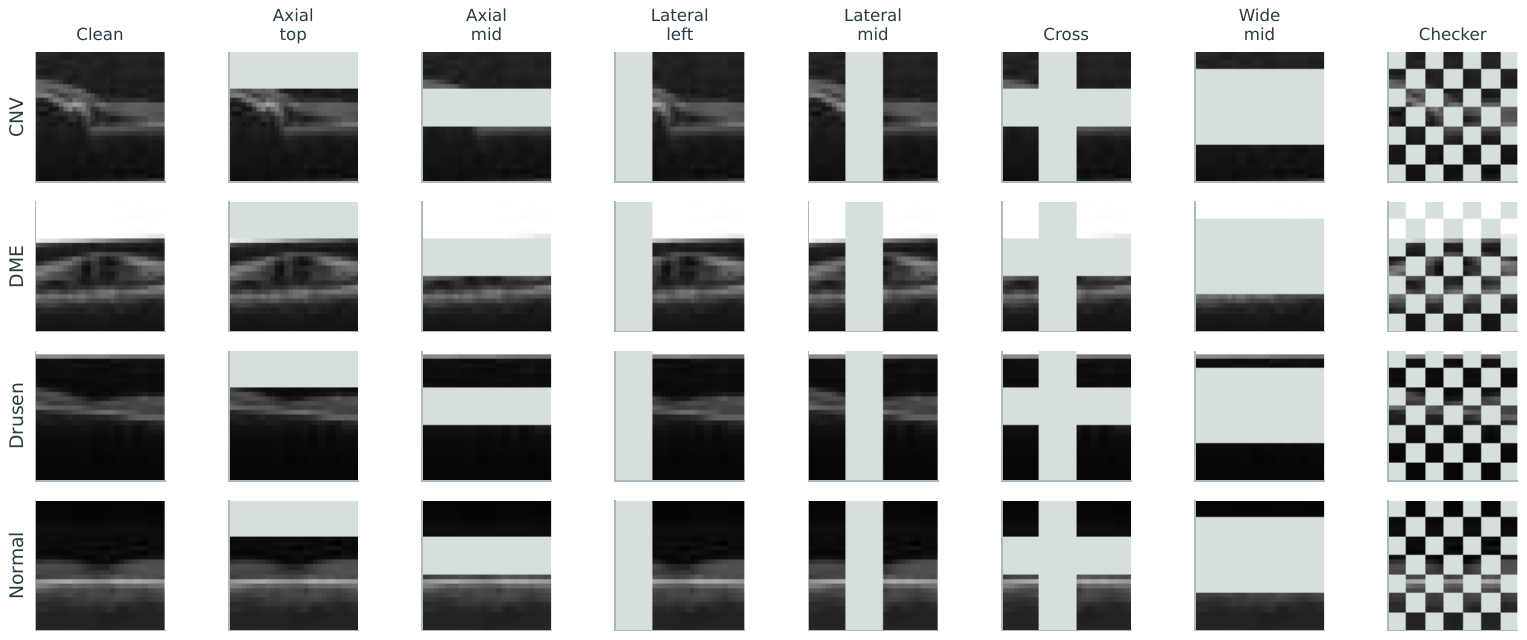}{Real OCTMNIST test scans under controlled tile-aligned visibility masks. Rows show representative test examples from each of the four clinical categories (CNV, DME, drusen, normal). Shaded regions indicate withheld tiles excluded from feature extraction.}{Four real clinical retinal OCT examples displayed across clean, familiar stripe, and novel compound/checkerboard visibility masks.}{views}

\begin{table}[t]
\caption{Predefined visibility mask families in $7 \times 7$ tile coordinates.}
\label{tab:masks}
\centering\small
\begin{tabular}{lll}
\toprule
Family & Geometry & Missing tiles\\
\midrule
Clean & None & 0/49\\
Known axial & Three row stripes & 14/49\\
Known lateral & Three column stripes & 14/49\\
Novel cross & Intersecting stripes & 24/49\\
Novel wide & Four row bands & 28/49\\
Novel checker & Alternating cells & 25/49\\
\bottomrule
\end{tabular}
\end{table}

\subsection{Comparison Methods and Implementation}
Seven predictors share identical training data and standardized features (Table~\ref{tab:methods}): \textbf{Mean-fill}, \textbf{Block-cov}, \textbf{Cond-mean}, \textbf{Marginal}, \textbf{Direct}, \textbf{Fixed-mix}, and \textbf{\method}. Complete-image and direct logistic heads use inverse regularization $C_{\mathrm{LR}} = 0.10$ and $0.06$, respectively (max 350 iterations), implemented with standard numerical libraries and \texttt{scikit-learn} \citep{pedregosa2011}. Temperatures minimize tuning NLL over $\log T \in [-2, 2]$, and the fusion gate is fitted via L-BFGS with an unpenalized intercept.

\begin{table}[t]
\caption{Mechanism-level ablation structure across evaluated predictors.}
\label{tab:methods}
\centering\footnotesize
\begin{tabular}{lcccc}
\toprule
Method & Joint $C$ & MC & Direct & Gate\\
\midrule
Mean-fill & -- & -- & -- & --\\
Block-cov & block & -- & -- & --\\
Cond-mean & yes & -- & -- & --\\
Marginal & yes & yes & -- & --\\
Direct & -- & -- & yes & --\\
Fixed-mix & yes & yes & yes & scalar\\
\method & yes & yes & yes & case\\
\bottomrule
\end{tabular}
\end{table}

We evaluate accuracy, NLL, multiclass Brier score, 10-bin expected calibration error (ECE), classwise recall, standardized hidden-feature RMSE, and $\operatorname{tr}(\Sigma_g)$. For paired NLL comparisons against Direct, we average per-image loss differences across each mask group and compute 1,000-resample percentile bootstrap intervals over image indices \citep{efron1993}. We also audit paired prediction transitions (repairs versus new errors relative to Direct) and retrospective selective risk across retained fractions $\{0.2, 0.4, 0.6, 0.8, 1.0\}$.

\section{Results}

\subsection{Complete-Image Baseline Performance}
Table~\ref{tab:clean} reports unmasked performance on the 1,000 held-out OCTMNIST test images. The complete-image teacher achieves 0.472 accuracy and 1.346 NLL, while the mask-augmented direct head achieves 0.478 accuracy and 1.351 NLL. Validation-fitted temperatures remain close to unity (Table~\ref{tab:temp}). These modest baseline scores reflect the intentionally simple linear-statistic representation and establish the reference ceiling for evaluating relative degradation under missing observations.

\tabfile{clean}{Complete-image evaluation on all 1,000 held-out OCTMNIST test images.}{clean}
\tabfile{temp}{Validation-fitted temperature scaling parameters and fixed mixture weight.}{temp}

\subsection{Familiar versus Novel Visibility States}
Tables~\ref{tab:seen} and~\ref{tab:novel} and Figure~\ref{fig:performance} summarize performance across familiar and novel mask groups. On familiar stripes, Mean-fill drops accuracy to 0.403, whereas Cond-mean (0.465), Marginal (0.463), Direct (0.456), and \method{} (0.462) largely preserve complete-image performance.

\tabfile{seen}{Performance averaged across the six familiar stripe masks (6,000 paired image--mask evaluations).}{seen}
\tabfile{novel}{Performance averaged across the three strictly held-out novel compound masks (3,000 paired evaluations).}{novel}
\widefig{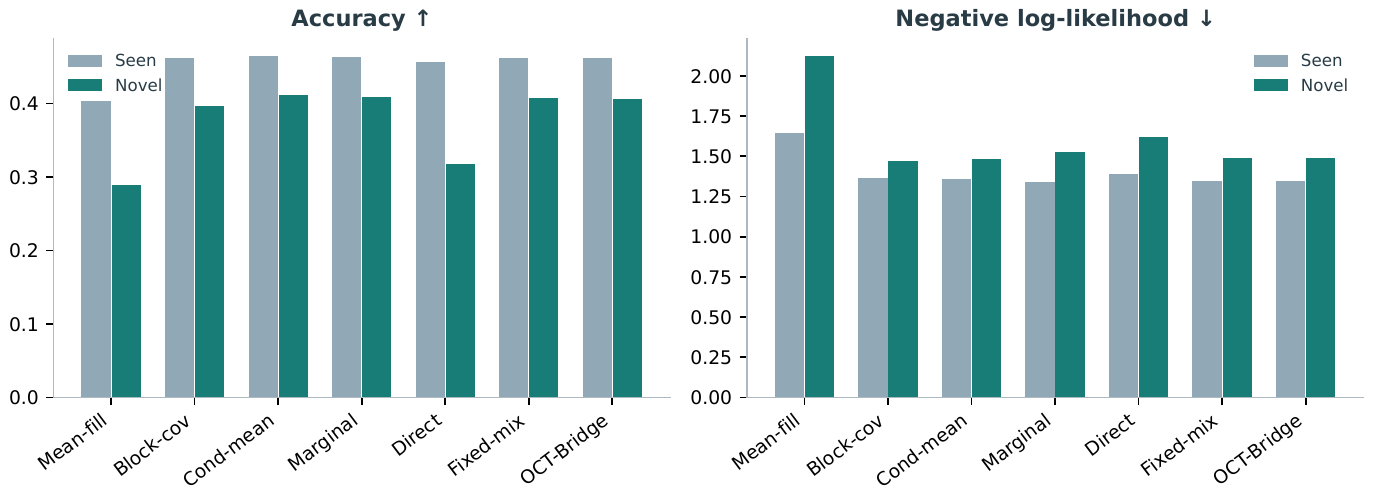}{Accuracy and NLL across familiar versus novel visibility geometries. Novel masks differ from training masks in both topology and missing area.}{Grouped bar charts comparing accuracy and NLL across seven methods on familiar and novel mask families.}{performance}

On strictly held-out novel masks, Mean-fill collapses to 0.289 accuracy and 2.124 NLL, and Direct degrades to 0.318 accuracy and 1.623 NLL. Cond-mean recovers 0.411 accuracy and 1.485 NLL. Marginalization slightly lowers accuracy (0.409) and increases NLL (1.527) relative to Cond-mean, though it improves Brier score (0.777 vs.\ 0.787). \method{} attains 0.407 accuracy, 1.491 NLL, 0.768 Brier score, and 0.162 ECE---improving over Direct by +8.9 percentage points in accuracy and $-0.132$ in NLL---yet performs virtually identically to Fixed-mix (1.492 NLL), while Block-cov achieves the lowest novel-mask NLL (1.471).

\widefile{mask_acc}{Per-geometry classification accuracy. A and L denote axial and lateral stripes; the final three columns are novel compound masks.}{mask_acc}
\widefile{mask_nll}{Per-geometry negative log-likelihood across all ten visibility states.}{mask_nll}
\widefig{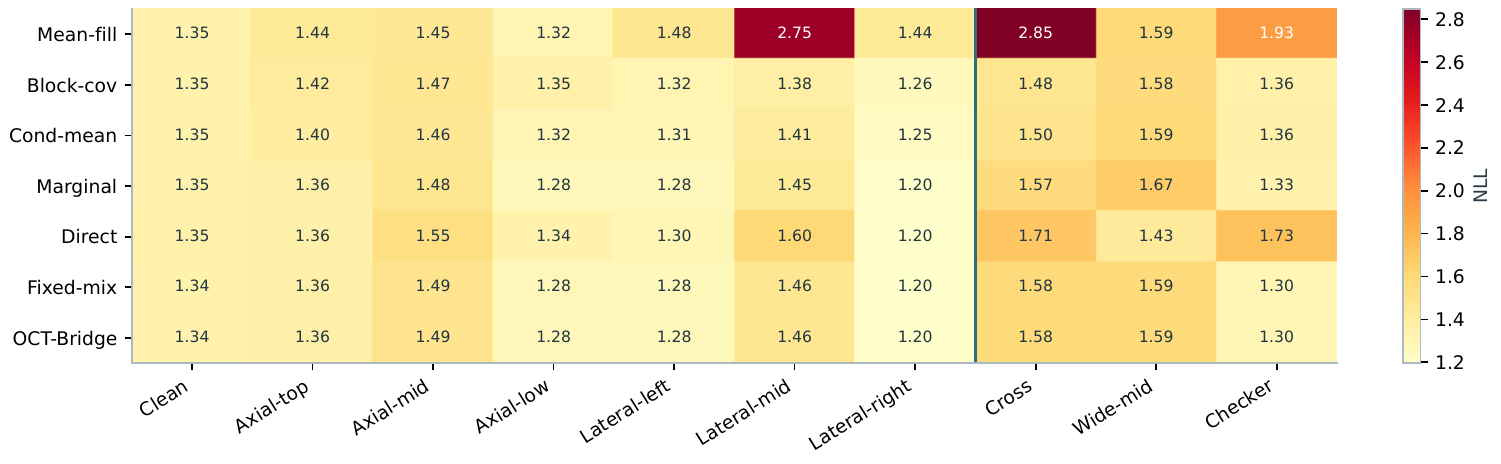}{Per-geometry NLL across all ten visibility states. The vertical divider separates familiar training masks from strictly held-out novel geometries.}{Annotated heatmap of per-mask NLL for all seven predictors across ten visibility geometries.}{heatmap}

Figure~\ref{fig:heatmap} and Tables~\ref{tab:mask_acc}--\ref{tab:mask_nll} reveal pronounced within-family heterogeneity: \method{} attains 0.474 accuracy on \textit{Checker} versus 0.351 on \textit{Wide-mid} despite comparable missing fractions ($\sim 51\%$ vs.\ $57\%$), reflecting the spatial dispersion of surviving tiles in the checkerboard pattern.

\subsection{Feature Recovery and Class-Logit Spread}
Table~\ref{tab:recon} and Figure~\ref{fig:reconstruction} audit standardized hidden-feature RMSE. Joint covariance outperforms Mean-fill on all nine masked geometries and consistently improves over Block-cov (e.g., on the middle lateral stripe, RMSE drops from 1.004 for Mean-fill to 0.414 for Block-cov and 0.402 for Joint, compared with 0.812 on the middle axial stripe).

\tabfile{recon}{Standardized hidden-feature RMSE and projected logit covariance trace $\operatorname{tr}(\Sigma_g)$ on test scans.}{recon}
\figfile{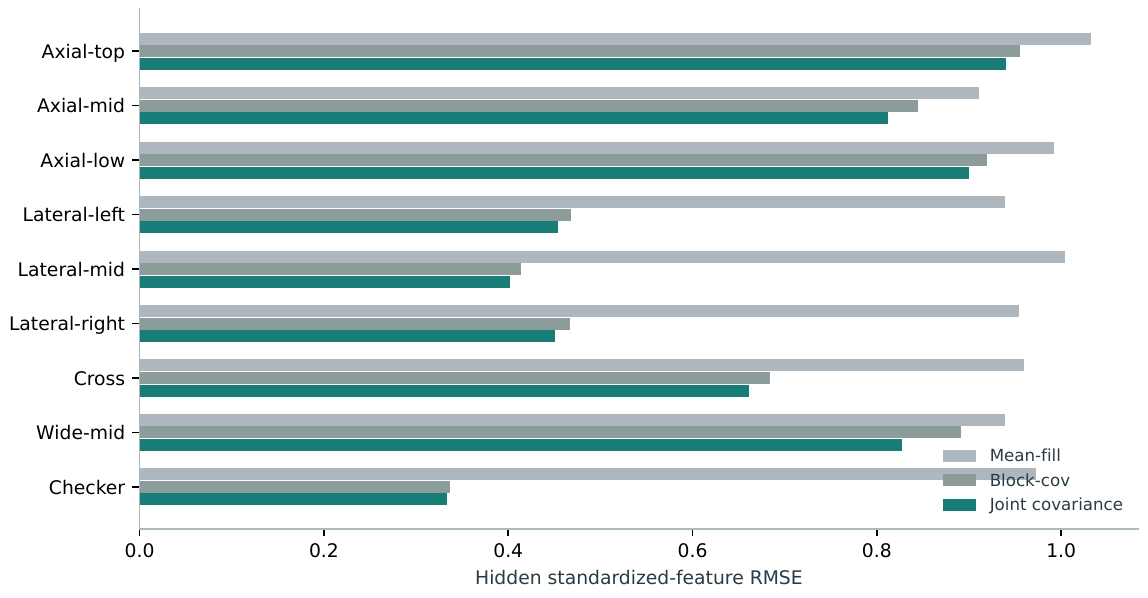}{Hidden-feature reconstruction RMSE across deterministic completion strategies (lower is better).}{Horizontal grouped bar chart comparing standardized hidden-feature RMSE for Mean-fill, Block-cov, and Joint covariance.}{reconstruction}

Figure~\ref{fig:spread} illustrates that feature recovery error and task-score uncertainty are distinct: \textit{Wide-mid} exhibits the largest logit-covariance trace (8.233), whereas \textit{Checker} has a much smaller trace (3.177) despite similar missing area. Moreover, lower hidden-feature RMSE does not automatically yield lower NLL, as Block-cov achieves slightly better novel-mask NLL than Joint Cond-mean.

\figfile{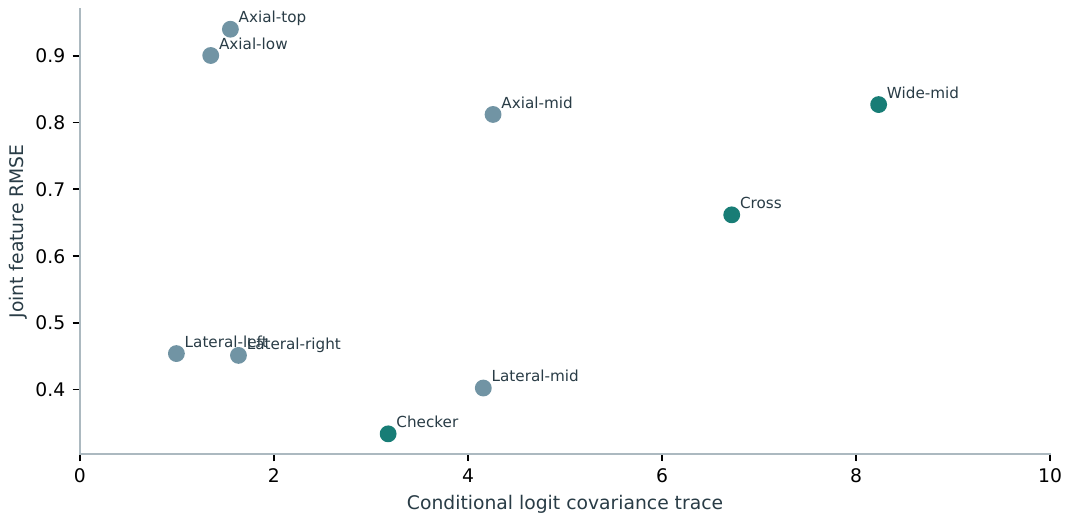}{Joint conditional-mean hidden-feature RMSE versus projected logit covariance trace $\operatorname{tr}(\Sigma_g)$ across the nine masked geometries.}{Scatter plot comparing hidden-feature recovery error against projected class-logit uncertainty trace.}{spread}

\subsection{Mixture Behavior and Adaptive Gate Ablation}
Validation-fitted Fixed-mix assigns weight 0.871 to the marginalized teacher. Table~\ref{tab:weights} and Figure~\ref{fig:weights} show that the adaptive gate concentrates tightly around $\sim 0.86$ across nearly all geometries, driven by a dominant intercept ($\approx 1.815$) and small standardized slopes (Table~\ref{tab:gate}). Because the marginalized branch consistently outperforms Direct on validation, the regularized gate rarely shifts weight away from completion, explaining the negligible gap between \method{} and Fixed-mix.

\tabfile{weights}{Distribution of learned case-specific fusion weights $\omega(x_O, M)$ on the marginalized teacher across geometries (Fixed-mix weight: 0.871).}{weights}
\figfile{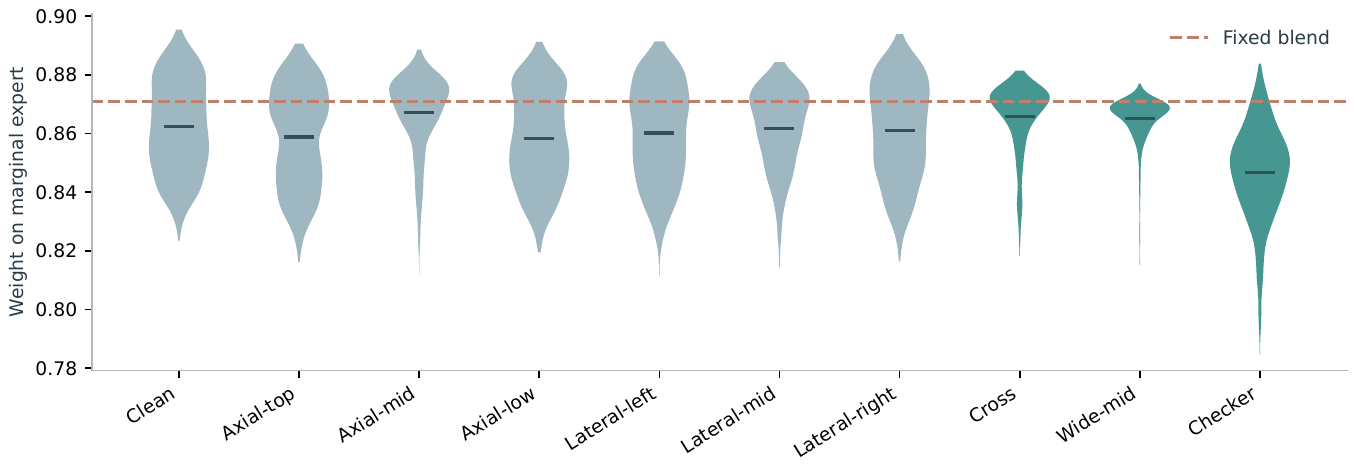}{Distribution of adaptive gate weights across held-out test masks relative to the fixed validation weight (dashed line).}{Violin plot of adaptive mixture weights across all ten visibility geometries.}{weights}
\tabfile{gate}{Standardized logistic gate coefficients fitted on the validation gate split.}{gate}

\subsection{Paired Uncertainty and Error Transitions}
Table~\ref{tab:bootstrap} and Figure~\ref{fig:intervals} present paired image-level bootstrap NLL differences relative to Direct. On novel masks, \method{} achieves a mean paired NLL reduction of $-0.132$ (95\% descriptive interval $[-0.178, -0.092]$), whereas the difference between \method{} and Fixed-mix is negligible. Table~\ref{tab:trans} decomposes prediction flips relative to Direct: on novel masks, \method{} repairs 13.4\% of image--mask pairs while introducing new errors on 4.5\% (net +8.9\% accuracy), compared with 1.8\% repairs versus 1.2\% new errors on familiar masks.

\tabfile{bootstrap}{Paired image-level bootstrap NLL differences relative to Direct (negative favors the listed method).}{bootstrap}
\figfile{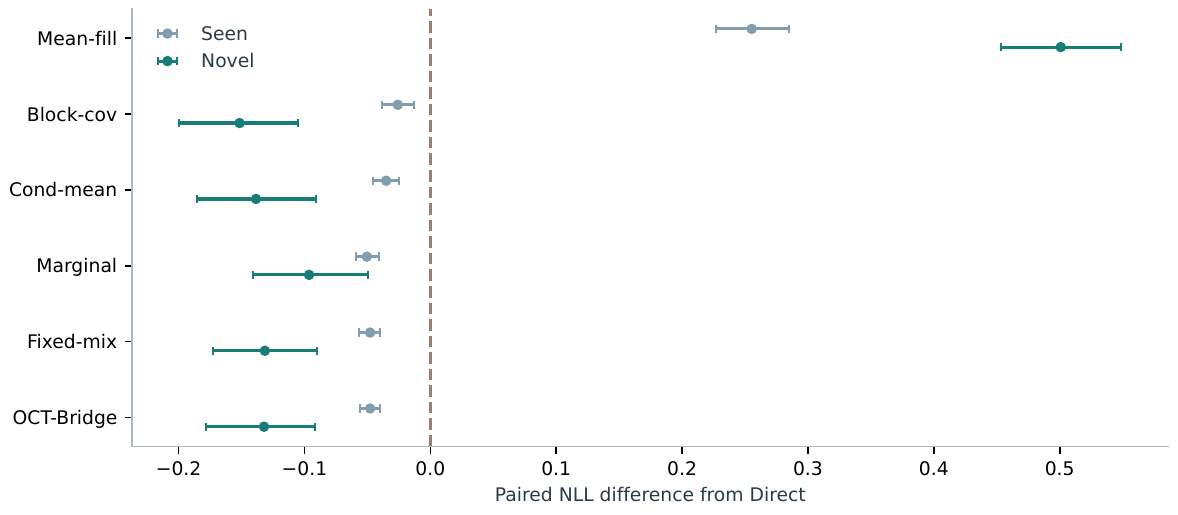}{Paired NLL differences with 95\% image-level percentile bootstrap intervals for familiar and novel mask groups.}{Forest plot of paired NLL differences relative to Direct across methods and mask groups.}{intervals}
\tabfile{trans}{Paired prediction transitions relative to Direct across all image--mask pairs.}{transitions}

\subsection{Class-Specific Failure and Selective Risk}
Aggregate gains obscure severe classwise disparities (Table~\ref{tab:classes} and Figure~\ref{fig:classwise}). On novel masks, \method{} achieves 0.949 normal recall and 0.651 CNV recall, but only 0.027 DME recall and 0.000 drusen recall. Direct exhibits lower normal recall (0.611) but retains nonzero drusen (0.061) and DME (0.067) recall. Thus, completion-driven aggregate gains come at the cost of minority-class collapse under the imbalanced training prior.

\tabfile{classes}{Classwise recall on novel mask geometries (750 image--mask pairs per clinical category).}{classes}
\figfile{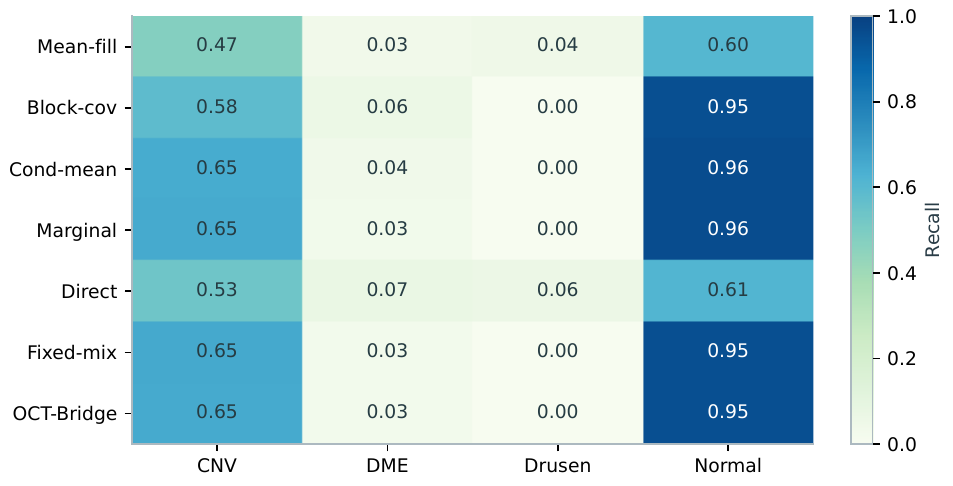}{Class-specific recall on novel masks, illustrating high majority-class recall alongside severe minority-class collapse.}{Heatmap of classwise recall across seven methods and four clinical OCT categories.}{classwise}

Retrospective selective risk curves (Figure~\ref{fig:risk}) show that retaining only the top 20\% most confident novel-mask predictions still leaves \method{} with an error rate of approximately 35.2\%, confirming that confidence-based abstention does not resolve underlying class imbalance or representation limits.

\figfile{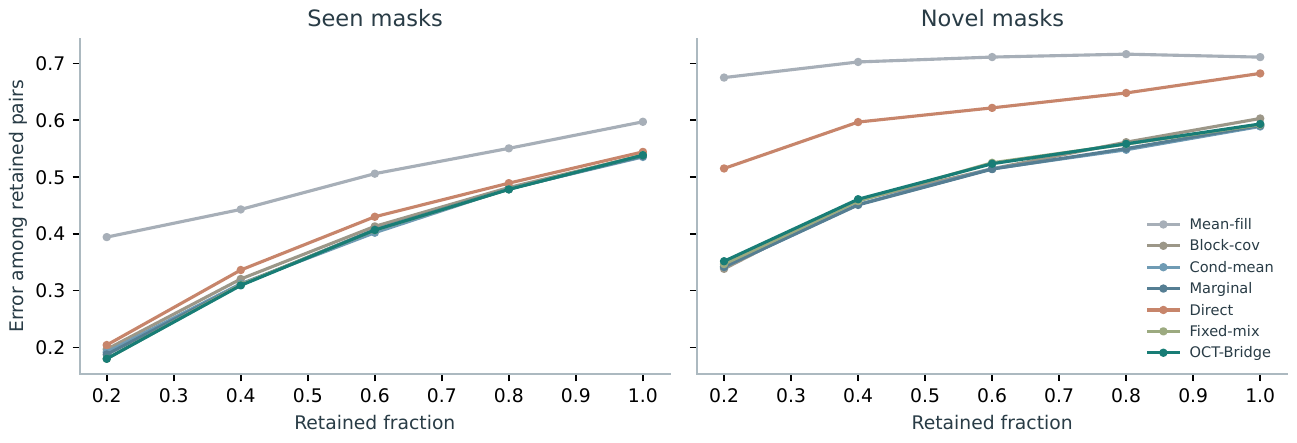}{Retrospective selective risk versus retained image--mask fraction ranked by maximum predicted probability.}{Two risk--coverage plots comparing all seven predictors on familiar and novel mask groups.}{risk}

\subsection{Retrospective Class-Prior Sensitivity}
Because the official OCTMNIST test set is balanced (25\% per class) whereas the training split is heavily skewed, we conducted a post-hoc diagnostic dividing predicted class probabilities by the empirical training class prior and renormalizing (corresponding to a uniform target prior under label shift, with no parameter refitting). As shown in Table~\ref{tab:prior}, \method{} novel-mask accuracy rises from 0.407 to 0.428 and NLL drops sharply from 1.491 to 1.232; drusen recall recovers from 0.000 to 0.616 while normal recall shifts from 0.949 to 0.411. While strictly exploratory, this diagnostic demonstrates that much of the observed minority-class failure is driven by prior mismatch rather than spatial missingness alone.

\tabfile{prior}{Exploratory uniform-prior reweighting diagnostic on novel masks (post hoc, no refitting).}{prior}

\section{Discussion}

\subsection{Feature Transport Without Claiming Acquired Evidence}
Conditional feature transport consistently outperforms unconditional mean filling and transfers complete-image knowledge to unseen compound masks far better than a mask-augmented direct expert. Crucially, transported statistics remain conditional inferences rather than newly acquired retinal measurements; low average RMSE cannot certify the presence or absence of localized pathology in an individual scan.

\subsection{Limits of Gaussian Logit Marginalization and Gating}
Although our moment propagation is exact under a conditional Gaussian feature model, real OCT statistics can be skewed or multimodal across disease categories. Consequently, Gaussian logit spreading worsens novel-mask NLL relative to Cond-mean (1.527 vs.\ 1.485) even while improving Brier score and ECE. Similarly, the near-identical performance of \method{} and Fixed-mix cautions against unnecessary gating complexity when one expert dominates on validation.

\subsection{Class Imbalance, Limitations, and Data Ethics}
Severe minority-class collapse (zero drusen recall under primary evaluation) highlights why aggregate accuracy and NLL are insufficient for clinical imaging audits. Several limitations bound this study: (i) OCTMNIST consists of $28 \times 28$ crops evaluated with linear-statistic heads rather than full-resolution clinical OCT volumes and deep backbones; (ii) novel compound masks confound topological novelty with higher missing-area fractions; (iii) global covariance estimation assumes a class-agnostic Gaussian distribution with input-independent conditional spread; (iv) distributed MedMNIST arrays omit patient-level scan identifiers, preventing patient-clustered inference; and (v) the uniform-prior reweighting diagnostic is retrospective.

All experiments exclusively use the publicly released, de-identified OCTMNIST benchmark derived from clinical retinal OCT scans \citep{kermany2018,yang2023}; no new human subjects were recruited, no clinical interventions were performed, and no protected health information was accessed.

\section{Conclusion}
We introduced \method, a tractable framework for incomplete retinal OCT that couples cross-statistic conditional feature transport, analytical covariance propagation into class-logit space, and probability-level fusion with a visible-only expert. On real clinical OCT scans from OCTMNIST, conditional feature transport substantially improves hidden-feature recovery and novel-mask classification over mean filling and direct masked prediction. However, Gaussian logit marginalization and adaptive gating do not uniformly outperform simpler baselines, and training-set class imbalance induces severe minority-class failure on the balanced test cohort. Auditing feature recovery, predictive uncertainty, and classwise recall jointly is therefore essential before deploying completion-based mechanisms in medical imaging workflows.

\bibliographystyle{ACM-Reference-Format-CitationOrder}
\bibliography{references}

\end{document}